# ***Inferring person-specific physiological controllers from gait and using them to predict changes with a body-aware CVAE***

Giacomo Severini, School of Electrical and Electronic Engineering, University College Dublin, Dublin, Ireland

Email: giacomo.severini@ucd.ie

## Abstract

Predictive simulations generate human movement from a model of the body and a rule for how it is controlled. They can be used to study how humans would walk after a change in the body or in the neural control. Current frameworks generate gait in two ways. The first is optimisation, in which gait is the solution that minimises a cost such as metabolic energy. The second is imitation, in which a neural network learns to reproduce recorded movement. Optimisation produces a gait that is plausible but generic, and does not yet reproduce the walking of a specific person. Imitation reproduces the person, but stores control in network weights that cannot be changed to simulate an impairment or a recovery. Here we propose to infer, from a person's gait, the parameters of a physiologically constrained controller made of central pattern generators and spinal reflexes. We trained body-aware conditional variational autoencoders on large databases of simulated walking. One network used joint kinematics only, and the other also used EMG. We tested both on healthy adults who were not used for training. The inferred controllers walked on the models of almost all participants. Their accuracy was close to that of tracking each person, at a small fraction of the computational cost. Participants who walked alike received similar controllers. We then used the latent space as the space in which a person's controller can change. In three participants, a search in this space, with walking as the only criterion, predicted gaits with weak plantarflexors, with altered stretch reflexes and with merged CPG bursts. A search on energy cost found cheaper gaits at the same speed. This methodology represents a new framework for predictive simulation where a person's gait is first mapped to a space of physiological controllers, and changes are then predicted by searching that space, without assuming a cost.

## Introduction

In predictive simulations of gait, walking emerges from a model of the body and a generative rule for how it is controlled [1]. Given a musculoskeletal model, the simulation returns the muscle excitations, joint motion or forces that the rule produces, often with the aim of studying the effect of a change in the body or in the task before it is made. For this reason, predictive simulations have long been proposed as a tool to simulate impairment [2–4], to inform clinical decisions and to help design assistive devices [5]. For these applications to become feasible, the simulation needs to represent a specific person rather than an average body [6].

In most predictive simulations, the rule that generates gait is the minimisation of a cost, typically a weighted sum of terms such as metabolic energy, muscle activation and joint accelerations [7, 8]. The cost can be minimised directly over the states and controls of the movement [8] or used to tune the parameters of a neural controller that drives a forward simulation [9, 10]. Optimality is a well-established principle of motor control and describes human movement well in general, but individual people do not always walk at the optimum of the costs used in simulation [11, 12] and may settle on behaviours that are good enough rather than optimal [13, 14]. We recently showed that gaits minimising standard cost functions did not match the measured gait of any individual, even across a range of cost weights [15]. The walking behaviour of a person, represented by their data, can be reproduced more closely by tracking them [6, 16, 17] or by imitation learning [18–21], but these approaches either require a lengthy optimisation that yields a single solution for each person, or represent control as a distribution, but over parameters that have no physiological meaning.

A representation of control that is both physiologically meaningful and personalised would allow the gait of an individual to be reproduced and then modified at the level of control. Reflex-based controllers generate walking from spinal feedback loops [9, 10], and hybrid controllers add central pattern generators (CPGs) that set the rhythm and timing of muscle activity [22, 23]. These controllers have tens to hundreds of parameters, which are usually found by optimisation.

In simulation-based inference [24, 25] a neural network is trained on a large dataset with known parameters, and it returns, for new data, the parameters that are likely to have produced it. Here we applied this approach to a physiologically constrained hybrid CPG/reflex controller. We trained conditional variational autoencoders [26] on synthetic databases of simulated walking, built from the tracked gaits of healthy adults derived from an open dataset [27], to infer a person's controller from their gait and body, either from kinematics only or from kinematics and EMG. We tested whether the inferred controllers walk on each person's own model, how closely they reproduce the person's gait compared with tracking, and whether people who walk alike receive similar controllers.

A controller with explicit parameters, inferred for a specific person, also allows prediction, without necessarily forcing optimality. In fact, the body or the control can be changed, and the person's gait after the change can be simulated. In predictive simulations, such a change is usually followed by a new optimisation of the controller [2, 5], which again requires a cost to be assumed. A generative network, however, returns, for each person, not one controller but a space of controllers that are compatible with that person's gait and body.

Here we tested, in three participants, whether changes can be predicted by searching this space. We imposed a change in the body (plantarflexor weakness, an ankle exoskeleton), in the reflexes (stretch-reflex gains), in the CPG (merged bursts) or in the task (a lower energy cost), and we let the controller adapt only within the latent space of the network. Together, these two steps form a framework for person-specific prediction. First a person's gait is mapped to a space of physiological controllers, and changes are then predicted by searching that space.

# Methods

## Participants

We used the open dataset of Van Criekinge et al. [27], with full-body motion capture, ground reaction forces and surface EMG of 138 able-bodied adults walking overground at self-selected speed. Of the healthy adults, 118 could be given a scaled model. The static trials of the other 20 were duplicated (11), had missing or corrupted markers (5), gave implausible segment scaling (3) or a body mass inconsistent with the force plates (1). We designed two analyses on different subsets of these 118 participants. The kinematics-only analysis used all 118 healthy adults, split into 80 training and 38 test participants. The kinematics+EMG analysis used the 93 healthy adults with at least one usable EMG channel (33 with all channels, 60 with some), split into 56 training and 37 test participants stratified by age.

## Models and measured gait

All simulations used the planar H0918 model in SCONE [28] with the Hyfydy simulation engine [29]. The model has nine degrees of freedom, a trunk fixed to the pelvis, nine muscle-tendon units per leg and two contact spheres per foot. Each model was scaled to the participant's static trial, with maximum isometric forces scaled by body mass to the power 2/3 [30]. Joint angles were computed by OpenSim inverse kinematics [31] on the scaled model. A stride was one left gait cycle, resampled to 360 points. Each stride was described by the hip, knee and ankle angles of both legs, by pelvis tilt, by five timing features and by the EMG of both legs (described below). The timing features were stride time and stride length, both normalised by leg length, and the timing of left foot-off, right foot-off and right foot strike. From the dataset we used the EMG of tibialis anterior, gastrocnemius, semitendinosus, biceps femoris, rectus femoris and vastus lateralis of both legs, sampled at 1000 Hz. Envelopes were obtained by high-pass filtering at 20 Hz, full-wave rectification and low-pass filtering at 6 Hz (fourth-order zero-phase Butterworth filters). The EMGs were cut on the same strides as the kinematics and mapped to five model muscles per leg: hamstrings, rectus femoris, vasti (vastus lateralis), gastrocnemius and tibialis anterior. The hamstring channel was the mean of semitendinosus and biceps femoris when both were usable (162 of 236 legs), and the usable one otherwise (semitendinosus on 21 legs, biceps femoris on 2). The remaining 51 legs had no usable hamstring channel. Each envelope was divided by its stride mean. A channel was usable if it was present in at least three strides and its envelopes had a mean pairwise correlation across strides of at least 0.3.

## Controller

The controller is a modified version of a previously published hybrid CPG/reflex controller [23] (Fig. 1). In this controller, each leg has a CPG whose phase drives a burst of excitation for each muscle group. Each burst has its own timing, width and amplitude, and the bursts of different muscle groups are coupled. A reflex layer adds length, velocity and force feedback, as in reflex controllers [9], and a pelvis-tilt reflex keeps the trunk upright [9]. For this study we made changes aiming at bringing the controller closer to known physiology, specifically: 1) We added a gait state to identify stance and swing in each leg. The swing phase of a leg starts only when that leg is unloaded and the hip is extended [32, 33]; 2) The pelvis-tilt reflex is scaled by the load on each stance leg [9, 34]; 3) Force feedback of the ankle and knee extensors can be excitatory in stance and is absent in swing [35]; 4) Each CPG burst can last at most 60% of the gait cycle (in the original implementation it could cover the whole cycle); 5) Stretch reflexes of soleus, gastrocnemius, tibialis anterior and vasti have separate gains in stance and swing, where the original controller used the same gains in every phase [36].

The controller has 161 parameters: 71 reflex gains and offsets, 7 pelvis posture parameters, 48 CPG burst timings and amplitudes, 26 CPG couplings and 9 parameters regulating the rhythm of gait and the stance-to-swing transition. The reflex, posture and burst-amplitude parameters are shared by the two legs, while the burst timings, the couplings and the rhythm and transition parameters are separate for each leg.

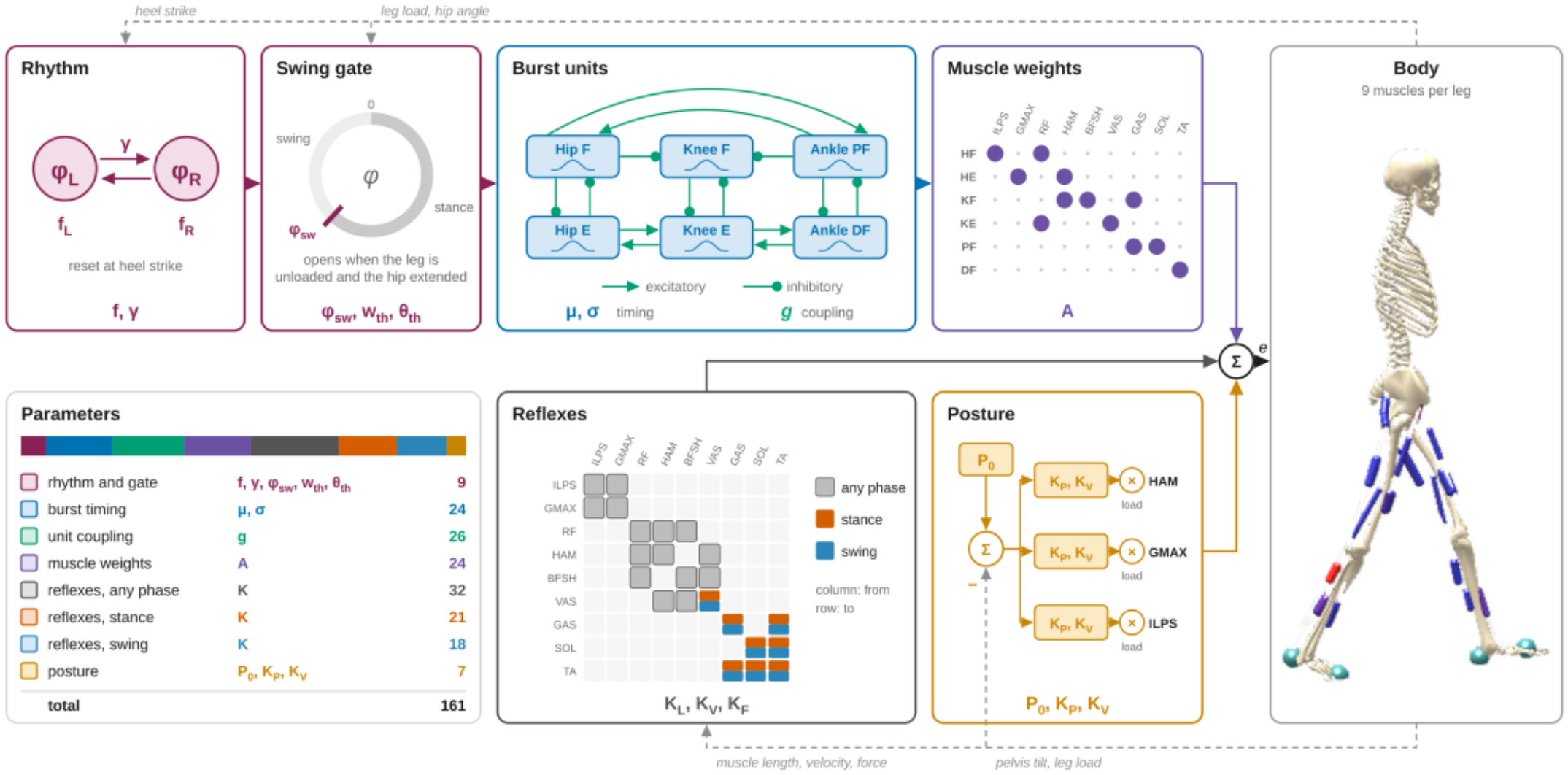

**Fig. 1. The controller**. Each leg has a rhythm generator whose phase is reset at heel strike. A swing gate opens when the leg is unloaded and the hip is extended. The phase drives six burst units, one each for flexion and extension at the hip, knee and ankle. These units excite or inhibit each other and are mapped to the nine muscles of each leg through the muscle weights. Reflexes add feedback from muscle length, velocity and force, with separate gains in stance and swing for the distal muscles. A posture layer keeps the pelvis upright, scaled by leg load. All contributions are summed into the excitation of each muscle of the planar SCONE model. Dashed lines show sensory feedback. The Parameters panel lists the 161 parameters by group.

## Tracking

We tracked the data of each participant in two ways, once with and once without EMG (called, respectively, kinematics+EMG and kinematics-only analyses). In the kinematics-only analysis, a first CMA-ES [37] run of 250 evaluations optimised the initial state alone, and then three runs of 1,500 evaluations, each from a different starting controller, optimised the controller and the initial state together. The run achieving the best overall tracking score among the three was kept for further analysis. In the kinematics+EMG analysis, CMA-ES minimised a cost with two parts. The first part kept speed and stride length close to the participant’s measured values and penalised effort, high ground reaction forces, step asymmetry and pelvis velocity. The second part penalised the simulation for leaving the participant’s mean ± 1 SD of the hip, knee and ankle angles, pelvis tilt and the usable EMG channels of each leg. Each participant was tracked from two random seeds, for 1,000 generations each.

Since many parameter sets can produce similar gaits, two people who walk alike can end up with tracked controllers far apart in parameter space. We therefore moved each tracked solution as close as possible to a common reference controller while keeping its tracking cost within 3% of the tracked value, so that similar gaits are paired with similar controllers when the network is trained. The references were two generic solutions, obtained by fitting the controller on the unscaled H0918 model to the population corridors of the measured kinematics (kinematics-only analysis) or of the measured kinematics and EMG (kinematics+EMG analysis).

Distance, in the control space, to the reference was the root-mean-square difference over all parameters. Each parameter difference was divided by 0.05 times the absolute reference value plus 0.01. With this scaling parameters with a reference close to zero are not given excessive weight.

The solution was first moved along a straight line towards the reference as far as the 3% tracking tolerance allowed. Then, in repeated passes, each group of parameters belonging to one reflex pathway or one CPG burst was moved towards the reference by its full remaining distance, or by a half or a quarter of it if the full move exceeded the tracking tolerance. The procedure took about 220 simulations per participant.

## Synthetic databases

The network learns from a synthetic database of simulated walking, derived from the tracking data. Each database entry pairs a controller, meaning a full parameter set for the neural controller, with the gait it produces on a given body: joint angles, timing features and, in the kinematics+EMG analysis, the muscle activations. In the database, the body is described by five descriptors: log leg length, log body mass, and the ratios between the scale factors of femur and tibia, foot and leg, and torso and leg. The database gives the network many examples of which controllers produce which gaits. We built two databases with the same procedure, one for each analysis (kinematics-only and kinematics+EMG). The kinematics-only database was built from the solutions of the kinematics-only tracking, and its entries pair controllers and bodies with simulated joint angles and timing features. The kinematics+EMG database was built from the solutions of the kinematics+EMG tracking, and its entries also include the simulated muscle activations, which stand in for measured EMG during training.

Each database was built around seeds, which were the tracking solutions of the training participants whose tracked gait had a joint-angle error of 12° or less. Each seed was simulated on its own model, and new controllers were generated around it in five ways. First, Gaussian noise was added to all parameters, with an SD between 0.05 and 0.4 times the SD of each parameter across seeds (up to 300 walking gaits per seed). Second, the seed was moved along the first ten principal components of the seeds, up to ±3 SD, so that parameters changed together in the directions in which participants differ (up to 200). Third, new controllers were placed on the line between the seed and another seed, from half a step before the seed to half a step beyond the partner. In this procedure each seed was paired with its five nearest and five random other seeds (up to 200). Fourth, the seed was simulated on four other training models, the two most similar and two at random, so that similar controllers appear on different bodies (up to 300). Fifth, short CMA-ES runs of 150 evaluations moved the seed towards a cadence 0.85, 0.92, 1.08 or 1.15 times its own, or halfway or fully towards the gait of two other training participants. Every walking evaluation of these runs was kept, together with 15 small perturbations around each result (about 1,000 per seed). Finally, we checked how well the database covered the measured gaits. For each measured stride of the training participants, we found the most similar gait in the database. Where the difference was more than 5° (root-mean-square over the six joint angles), we generated new controllers whose gait moved towards that stride. This continued until 95% of the measured strides had a database gait within 5°, or until the database had grown by 10%.

Only gaits that stayed upright for 5 s were kept. The kinematics-only database has 98,633 gaits on 77 training models from 68 seeds, and the kinematics+EMG database has 79,333 gaits on 55 training models from 50 seeds.

## Network

We trained two CVAEs [26], one on each database: a kinematics-only network and a kinematics+EMG network (Fig. 2A). Each network learns the distribution of the 161 standardised controller parameters given a condition. In both networks, the condition contains 24 principal components of the joint-angle curves, the five timing features, the five body descriptors and a flag marking whether these descriptors are given. During training the body descriptors were removed in 30% of the cases, so that the network learned to infer a controller with or without the body.

In the kinematics+EMG network, the condition also contains 12 principal components of the EMG features (consisting of each of the 10 channels resampled to 36 points over the gait cycle) and 10 bits marking which channels are present. During training, synthetic gaits were given the patterns of missing channels found in the participants (14 different patterns), with 30% of samples kept complete, so that the network learns to work with both complete and incomplete EMG information.

In both networks the latent space had 32 dimensions, the hidden layers 512 (kinematics-only) or 640 units (kinematics+EMG), and the weight of the KL term was 0.21. Training used mini-batches of 256, a learning rate of $5 \times 10^{-4}$ halved every 40 epochs, weight decay of $10^{-2}$ and up to 400 epochs. During training, Gaussian noise (SD 0.25, in standardised units) was also added to the body descriptors. Each network was trained using this procedure and then fine-tuned on measured data, with the training participants’ measured strides as input and their tracking solutions as targets (learning rate $10^{-4}$; Fig. 2B).

Measured gaits differ systematically from tracked and simulated ones, so both networks used an input correction with three parts. First, the measured input was shifted and scaled, separately for each input feature, so that the training participants’ measured gaits had the same mean and SD as their tracked gaits. This correction was computed only on the training participants and then applied unchanged to the measured input of every participant (including the testing ones).

Second, during training, half of the synthetic gaits received a random measured residual, consisting of the difference between one measured stride of a training participant and that participant’s mean stride, divided by the square root of that participant's number of strides to match the variability of a mean stride. This taught the network to tolerate the noise of measured gaits. Third, training stopped at the epoch where the network best predicted the solutions of held-out training participants from their measured input. At inference, each participant was represented by their mean stride, from which the network drew a set of 300 controllers (Fig. 2C). The draw nearest to the mean of these is the central controller of an individual.

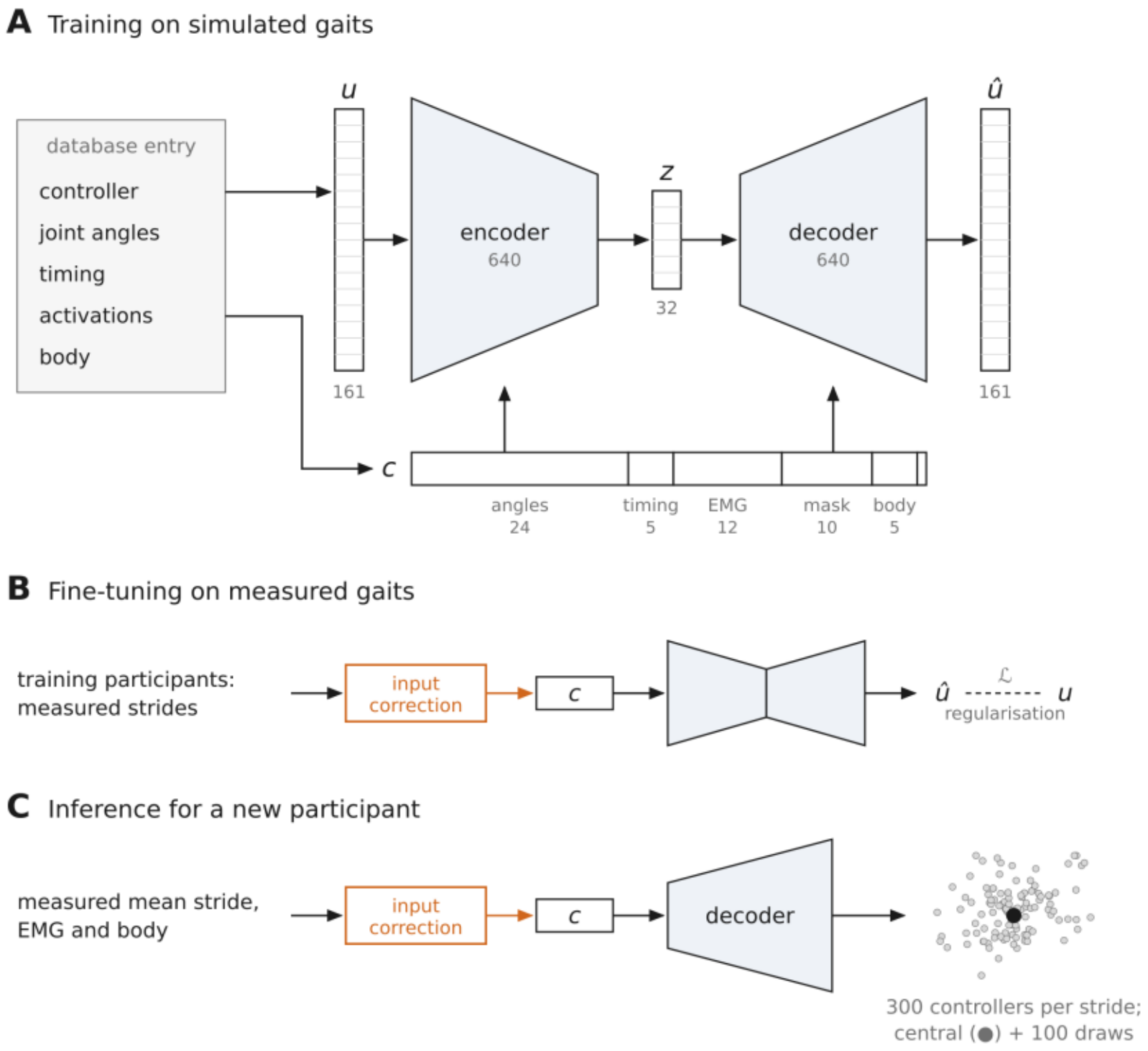

**Fig. 2. The kinematics+EMG network.** (A) Training on the synthetic database. The controller $u$ and the condition $c$ enter the encoder. The condition contains the principal components of the joint angles and EMG, the timing features, the channel-presence mask and the body descriptors with their flag. The decoder reconstructs $u$ from the latent variable $z$ and $c$. (B) Fine-tuning on the measured strides of the training participants. After the input correction, the network output $\hat{u}$ is fitted to each participant's regularised tracked solution $u$. (C) Inference for a new participant. The corrected mean stride, EMG and body form the condition, and the decoder draws a set of controllers. The central controller (●) and 100 random draws are then simulated. The kinematics-only network is the same without the EMG inputs.

## Evaluation

For each participant, the central controller and 100 further random draws were simulated on the participant's own model for 5 s. A simulation walked if the model did not fall in those 5 seconds. For each walking simulation we computed the joint-angle error (root-mean-square difference over the six joint angles from the measured mean stride) and the stride-time error. We also computed the score used for tracking: in the kinematics-only analysis it combines the joint-angle, pelvis-tilt and trunk-tilt errors with the stride-time error, and in the kinematics+EMG analysis it also includes the EMG shape error and the errors in speed, step length and foot-off. The best draw for a participant is the walking draw with the lowest tracking score. The joint-angle error of the best draw was compared with that of the participant's own tracked gait using a Wilcoxon signed-rank test. For the best draw and for the tracked gait of each participant, we also compared the vertical ground reaction force (GRF) of both legs with the participant's mean measured GRF over the gait cycle (root-mean-square error in body weights and correlation, in participants with valid force-plate strides), the walking speed (forward displacement of the pelvis over the stride divided by stride time) with the measured speed (stride length divided by stride time), and the muscle activations with the measured EMG envelopes (correlation per available channel, with the EMG delayed by 30 ms, averaged per participant).

To test whether similar gaits receive similar controllers, we computed for every pair of participants the gait distance (root-mean-square difference between their mean joint-angle curves) and the controller distance (root-mean-square difference between their mean inferred controllers, with each parameter divided by its SD in the database), and compared the two matrices with a Mantel test [38].

## Predicting changes

We tested whether the inferred controllers can be used to predict how a person would walk after different kinds of change. This analysis used the kinematics+EMG network and three of its test participants (SUBJ28, SUBJ112 and SUBJ96 in the original dataset, referred to below as P1, P2 and P3). The three participants were chosen to cover a range of body mass (63, 73 and 84 kg). The 101 controllers of each of these participants were simulated again for 20 s. In this analysis a simulation walked if the model did not fall in 20 s and took at least ten strides. The starting point of every prediction was the best inferred controller, that is the walking draw with the lowest tracking score.

The latent variable $z$ is a vector of 32 numbers, each drawn from a standard normal distribution, and $z = 0$ is the centre of the latent space. We shifted the decoder output so that this centre returns the best inferred controller. Since 99% of the controllers that the network draws for a person lie within a distance of 7.31 from the centre (the 99th percentile of the distance from the origin of a standard normal variable in 32 dimensions), we took this radius as the boundary of the person's inferred set. We simulated five changes:

(i) Plantarflexor weakness [2, 3]: the maximum isometric force of soleus and gastrocnemius of both legs was reduced in steps of 0.1, from 1 to 0.35 times its value. At each level, 100 values of $z$ were drawn from a Gaussian around the current centre, decoded and simulated for 20 s with the change. If at least 15% of the draws walked, the level was accepted and the centre moved to the mean $z$ of the walking draws, or to the walking draw nearest to it if the mean did not walk. Otherwise the level was repeated around the walking draws already found, with more draws (150, then 200) and a wider Gaussian (1.5 and 2 times), and then with a smaller step. Walking was the only criterion for selection. The controller accepted at each level was then simulated for 40 s, and the results reported below come from these simulations. The SD of the Gaussian was set for each participant in a short calibration with no change. A control chain with the same number of steps and no change measured the drift produced by selection alone, to control on whether the prediction comes from the successive draws or the changes. As a reference, the controllers inferred before the change (the best one and 50 draws around it) were also simulated after the change, with no search. The draws were kept within the 99% radius. In addition, the gait given to the network as condition was varied at random together with $z$ and updated from the walking draws at each level, so that the gait requested from the network could change with the body.

(ii) Increased stretch reflexes, as a simple representation of spasticity. Two properties of the reflex were changed separately: its gain and its modulation over the gait cycle. For the gain, the velocity gains of the soleus and gastrocnemius reflexes were multiplied by 1.25 to 8, in stance and swing. For the modulation, the swing gains were raised in steps of 12.5% until they equalled the stance gains, which removes the suppression of the stretch reflex in swing [36, 39]. Both were searched level by level as in (i), with no boundary and with the measured gait fixed as condition.

(iii) CPG burst timing, as a simple representation of merged muscle synergies [40, 41]. Two merges were applied to the left leg, in steps of 25%. In the first, the knee-extension and plantarflexion bursts were moved towards a common centre (the mean of the two centres, weighted by the muscle weights of each burst) and a common width that covers both original bursts. In the second, the six bursts were merged in the same way into two, one for hip extension, knee extension and plantarflexion and one for hip flexion, knee flexion and dorsiflexion. The merges were searched as in (ii). In (ii) and (iii) the change acts on parameters of the controller itself. These parameters were fixed at their new values after decoding, and the rest of the controller was free to adapt.

(iv) Energy cost, represented by selecting a gait with a lower metabolic cost of transport [42] at the same speed. The search was guided by cost. At each step, 60 values of z were drawn around the centre, and the centre moved to the mean of the six draws with the lowest cost of transport, corrected to the speed of the starting controller. The search stopped when the cost no longer improved (at most 16 steps), and the cheapest controller was confirmed in a 40 s simulation. It was run with and without the 99% radius as a boundary.

(v) Ankle exoskeleton, represented by a device on both legs with a mass of 0.88 kg per leg and a plantarflexion torque peaking at 0.54 Nm/kg at 53% of the stride, as the generic assistance of Poggensee and Collins [43, 44]. The best inferred controller was first simulated with the device worn without torque and with the torque on. The cost search was then run with the torque on, first for two to three steps and then for six more, and the longer search was repeated with the device worn without torque as a control.

Cost of transport is given relative to the best inferred controller with no change, because the absolute metabolic cost of the model is higher than human values.

## Statistics

Results are given as median [interquartile range]. Paired comparisons used the Wilcoxon signed-rank test ($\alpha = 0.05$). For the predictions, values are given for the three participants in the order P1, P2, P3.

# Results

## Tracking

All 118 participants were tracked in the kinematics-only analysis. In the kinematics+EMG analysis, 89 of the 93 participants were tracked. For the four, the tracking optimisation did not reach stable walking, and they were excluded from further analyses. The median joint-angle error of the tracked gait was 8.9° [7.7, 10.6] in the kinematics-only analysis and 7.3° [6.1, 8.5] in the kinematics+EMG analysis (Fig. 3A). The knee had the largest error (10.1° and 8.4°), followed by the hip (8.9° and 7.2°) and the ankle (5.9° and 5.2°) (Fig. 3B). In the kinematics+EMG tracking, gastrocnemius activation matched the measured EMG closely ($r = 0.82$ [0.73, 0.87]), tibialis anterior and vasti less closely (0.63 and 0.62), and the hamstrings poorly (0.24). Rectus femoris was weakly activated or inactive in most legs ($r = 0.07$ [0, 0.69]) (Fig. 3C). Stride time differed from the measured one by 4.1% [1.3, 7.8] in the kinematics-only tracking and by 10.5% [8.5, 13.4] in the kinematics+EMG tracking (Fig. 3D). The kinematics+EMG cost kept speed and stride length within windows but did not include stride time.

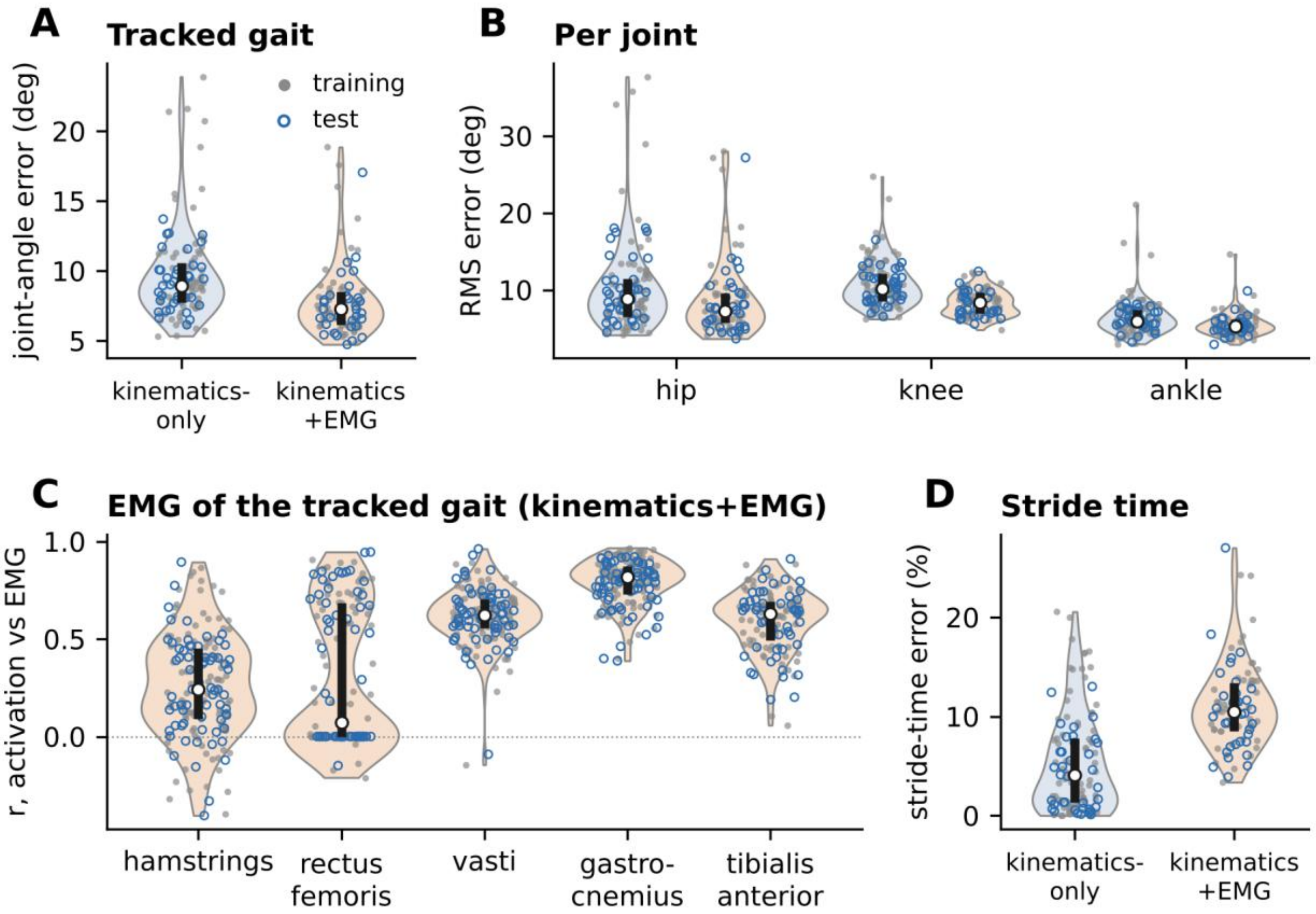

Fig. 3. Tracking quality in the kinematics-only (blue) and kinematics+EMG (orange) analyses. (A) Joint-angle error of each participant's tracked gait. (B) The same error for the hip, knee and ankle. (C) Correlation between simulated activation and measured EMG for each muscle and leg, in the kinematics+EMG analysis only. (D) Stride-time error of the tracked gait. Each violin shows the distribution over participants, with the median (white dot) and interquartile range (black bar). Points are individual training (grey) and test (open blue) participants.

## Walking with the inferred controllers

Almost every participant had at least one walking controller among the 101 drawn from the network. This was the case for 36 of 38 test and 76 of 80 training participants in the kinematics-only analysis, and for 35 of 37 test and 54 of 56 training participants in the kinematics+EMG analysis (Fig. 4). In test participants, 67% of all controllers walked in the kinematics-only analysis (2,579 of 3,838; median 82.5 of 101 per participant [40, 95]) and 65% in the kinematics+EMG analysis (2,413 of 3,737; median 74 [42, 97]). In training participants the shares were 49% (3,925 of 8,080; median 53.5 [15, 81]) and 60% (3,410 of 5,656; median 72 [31, 91]). Only the heaviest participant in the dataset had no walking controller in either analysis. This participant was more than twice as heavy as the average participant and 32% heavier than the heaviest participant with a walking controller.

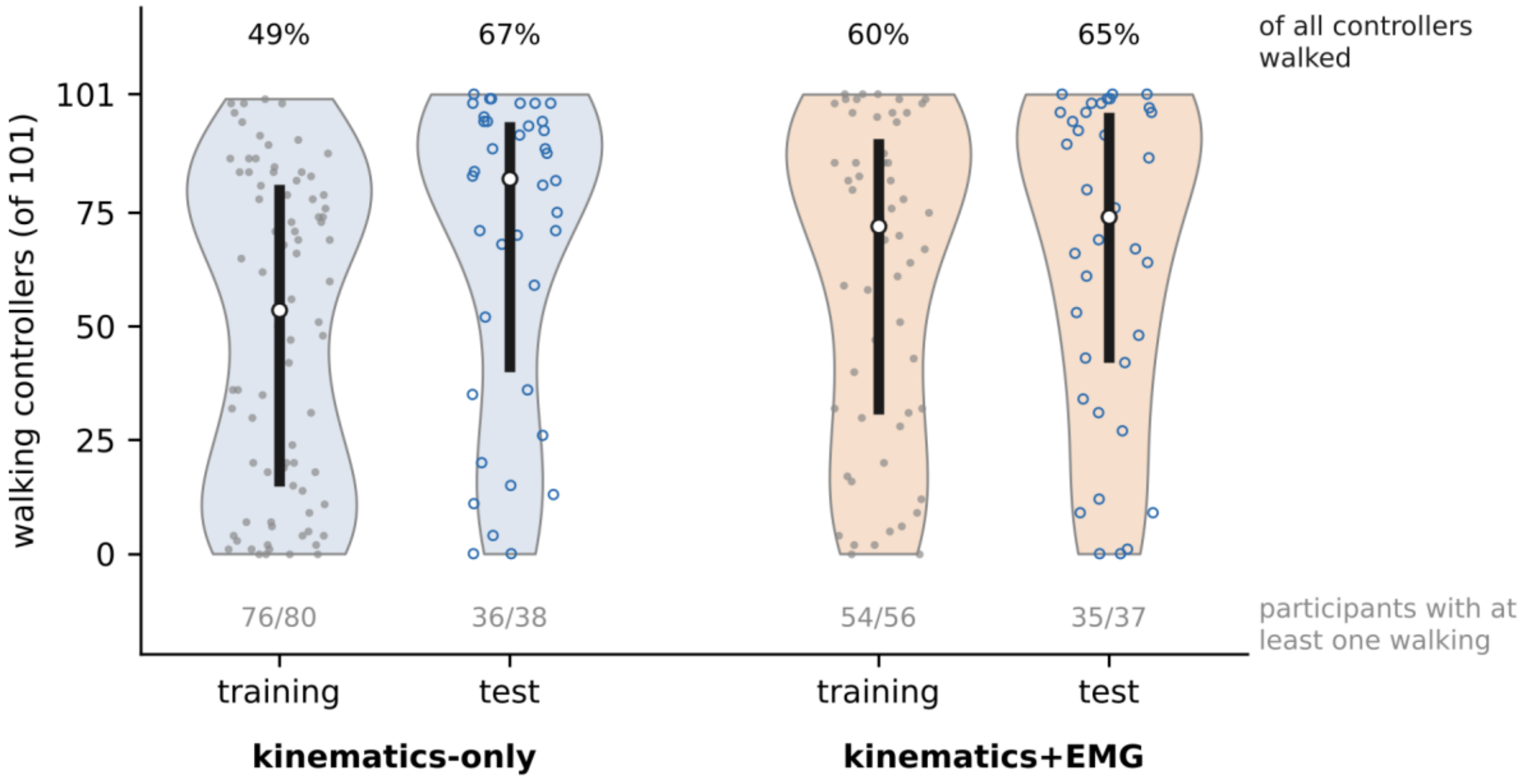

Fig. 4. Proportion of walking controllers on each participant's own model, for training and test participants in the kinematics-only (blue) and kinematics+EMG (orange) analyses. Each violin shows the distribution over participants, with the median (white dot) and interquartile range (black bar). Points are individual participants. The percentage above each violin is the share of all controllers in that group that walked. The fraction below is the number of participants with at least one walking controller.

In the kinematics-only analysis, the best inferred gait was as accurate as the participant's own tracking. In test participants its joint-angle error was 8.4° against 9.1° for tracking ($p = 0.07$), and it was equal to or lower than the tracking error in 20 out of 36. In training participants the joint-angle error was 8.4° against 8.8° for tracking ($p < 0.001$) and it was equal to or lower than the tracking error in 53 out of 76 (Fig. 5A).

In the kinematics+EMG analysis, the best inferred gait was slightly less accurate than the participant's own tracking. In test participants its joint-angle error was 7.8° against 7.1° for tracking ($p < 0.001$), and it was equal to or lower than the tracking error in 3 out of 32. In training participants the joint-angle error was 7.8° against 7.4° for tracking ($p < 0.001$), and it was equal to or lower than the tracking error in 8 out of 53 (Fig. 5B).

In test participants, the stride time of the best inferred gait differed from the measured one by 4.7% [1.2, 7.1] in the kinematics-only analysis and by 8.4% [4.4, 14.5] in the kinematics+EMG analysis, close to the error of the corresponding tracking (Fig. 5C). Fig. 5D–E shows the kinematics and muscle activations of a representative test participant from the kinematics+EMG analysis, with a joint-angle error of 4.7° for the tracked gait and 6.2° for the best inferred gait. Both simulations followed the measured knee and ankle angles and flexed the hip more than measured in late swing. Gastrocnemius and the two bursts of tibialis anterior were active at the measured times. The simulated hamstrings and vasti were active in early stance but not in late swing, where the measured EMG showed activity, and rectus femoris was silent after loading.

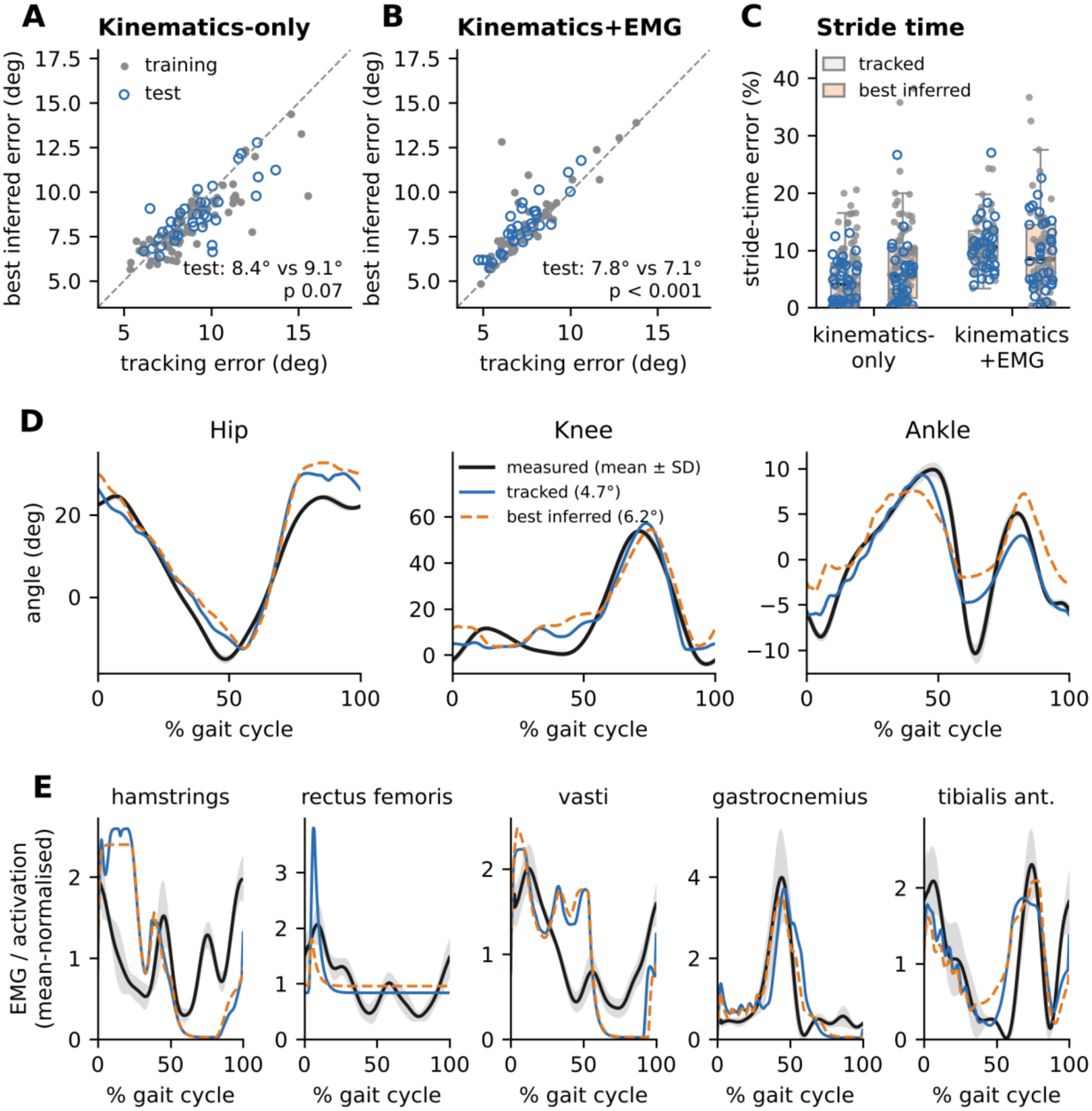

**Fig. 5.** Accuracy of the inferred gaits. (A–B) Joint-angle error of the best inferred gait against that of the participant's own tracking; dashed line: identity. (C) Stride-time error of the tracked gait and of the best inferred gait. (D–E) A test participant of the kinematics+EMG analysis, left leg: measured mean ± SD (black), tracked gait (blue) and best inferred gait (orange); EMG envelopes and activations are divided by their stride mean.

Table 1 compares the tracked and best inferred gaits of test participants on joint angles, vertical ground reaction force (GRF), muscle activity, walking speed and stride time. The GRF of the best inferred gaits correlated with the measured GRF about as well as that of the kinematics-only tracking ($r = 0.87$ and 0.89, against 0.86), and less than that of the kinematics+EMG tracking (0.95). The best inferred gaits walked close to the measured speed (median error 5.3% and 4.6%), while 32 of 34 kinematics+EMG tracked gaits were slower than measured (median −12%). With the kinematics+EMG network, the activations of the best inferred gaits correlated with the measured EMG as well as those of the tracking (r = 0.52 for both). With kinematics only, the activations correlated poorly with the measured EMG, both for the tracked gaits and for the best inferred gaits (r = 0.24 and 0.25).

**Table 1.** Quality of the tracked and best inferred gaits in test participants, median [interquartile range]. Joint angles: root-mean-square error over the six joint angles. Vertical GRF: root-mean-square error in body weights (BW) and correlation with the participant's mean measured GRF. EMG: correlation between simulated activation and measured EMG envelope, averaged over the participant's available channels. Speed and stride time: absolute error relative to the measured value. n: participants with a walking gait (in brackets, those with valid force-plate strides and with EMG).

| | Kinematics-only, tracked | Kinematics-only, best inferred | Kinematics+EMG, tracked | Kinematics+EMG, best inferred |
| --- | --- | --- | --- | --- |
| Joint angles, RMS error (°) | 9.2 [7.9, 10.1] | 8.4 [7.6, 9.4] | 7.2 [6.2, 8.0] | 8.0 [6.9, 9.0] |
| Vertical GRF, RMS error (BW) | 0.24 [0.22, 0.27] | 0.25 [0.22, 0.30] | 0.16 [0.14, 0.20] | 0.23 [0.18, 0.30] |
| Vertical GRF, r | 0.86 [0.84, 0.90] | 0.87 [0.81, 0.90] | 0.95 [0.91, 0.96] | 0.89 [0.84, 0.92] |
| EMG, r | 0.24 [0.18, 0.35] | 0.25 [0.19, 0.31] | 0.52 [0.45, 0.58] | 0.52 [0.45, 0.58] |
| Walking speed, error (%) | 7.7 [3.0, 11.5] | 5.3 [2.4, 9.2] | 12.2 [9.3, 13.6] | 4.6 [1.3, 15.0] |
| Stride time, error (%) | 4.0 [0.8, 7.1] | 4.7 [1.2, 7.1] | 10.3 [7.4, 12.3] | 8.4 [4.4, 14.5] |
| n (GRF; EMG) | 38 (24; 29) | 36 (23; 28) | 34 (27; 34) | 35 (28; 35) |

## Similar gaits have similar controllers

Participants who walked alike received similar inferred controllers (Fig. 6A–B). Across all pairs of participants, gait distance and controller distance were correlated in both analyses (kinematics-only: Mantel $\rho = 0.71$, $n = 118$; kinematics+EMG: $\rho = 0.78$, $n = 93$; both $p < 0.001$). The median controller distance was 0.15 and 0.20 SD units for the 10% most similar pairs of gaits, and 0.38 and 0.59 for the 10% most different pairs. For the tracked controllers, gait distance and controller distance were uncorrelated in the kinematics-only analysis ($\rho = 0.07$, $p = 0.14$) and only weakly correlated in the kinematics+EMG analysis ($\rho = 0.23$, $p = 0.004$), even after regularisation (Fig. 6C).

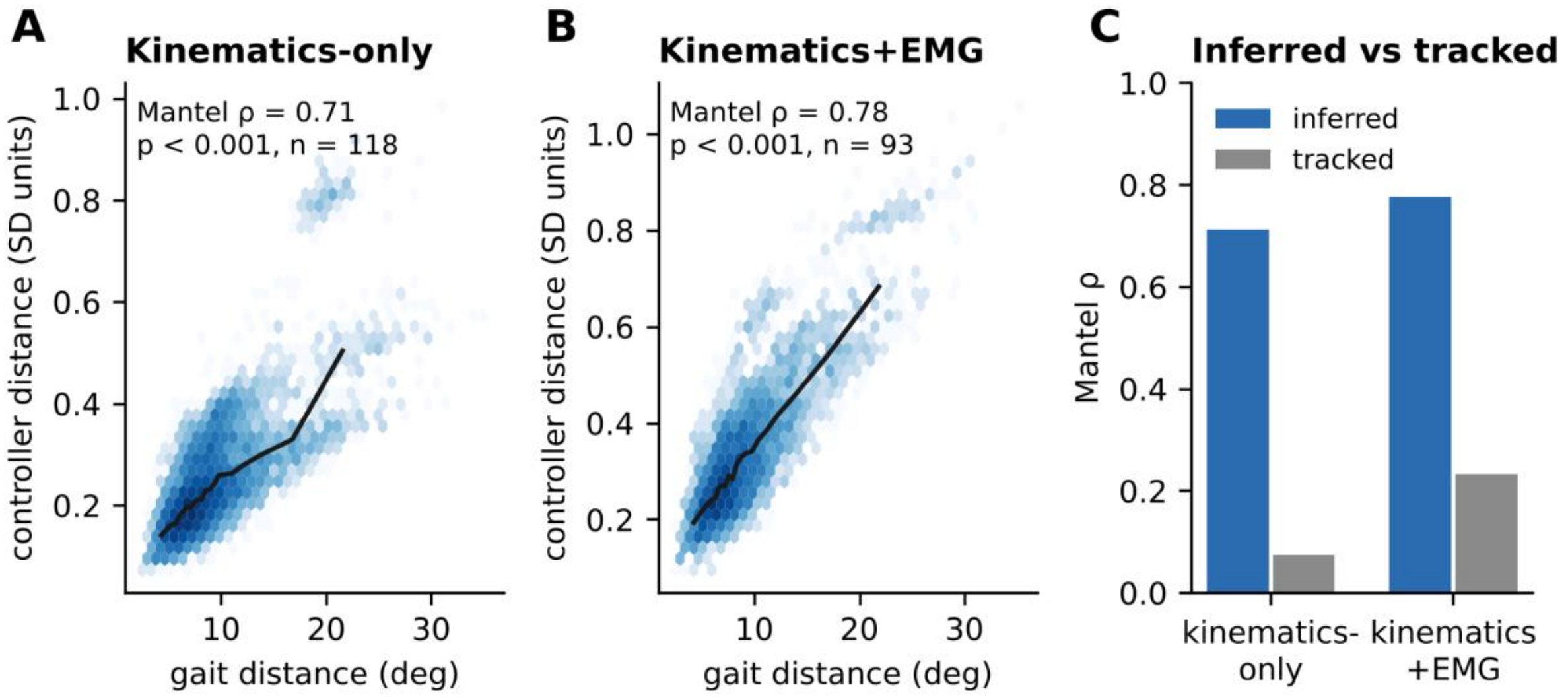

**Fig. 6.** Similar gaits, similar controllers. (A–B) Distance between the inferred controllers of two participants against the distance between their measured gaits, for all pairs, with the running median. Controller distance is the root-mean-square difference over parameters, each divided by its SD in the database. (C) Mantel correlation for the inferred controllers and for the tracked controllers after regularisation.

## Predicting changes with the inferred controllers

(i) Plantarflexor weakness. With weak plantarflexors, the inferred controllers needed to adapt (Fig. 7, Table 2). Without adaptation, 19, 31 and 0 of the 50 draws walked at a strength of 0.8 in P1, P2 and P3 respectively, and none walked at 0.6 or below in any participant (Fig. 7C). The search in the latent space reached a strength of 0.35 in all three participants, with 1,250 to 2,000 simulations each. At 0.35 the adapted controllers walked for 40 s, while the best inferred controllers fell. The adapted controllers walked at close to normal speed down to a strength of 0.6 (0.98 to 1.24 m/s) and then became slower and more costly (Fig. 7A–B). At 0.35 the participants walked at 0.59, 0.66 and 0.77 m/s, against 1.11, 1.19 and 1.12 m/s with no change, with a stride time 18 to 23% longer and a cost of transport 78%, 70% and 34% higher. Peak ankle dorsiflexion in stance increased from 8–10° to 20–28°, hip extension in late stance decreased from 12–15° to 1–3°, and the gastrocnemius burst at push-off was reduced (Fig. 7D–E).

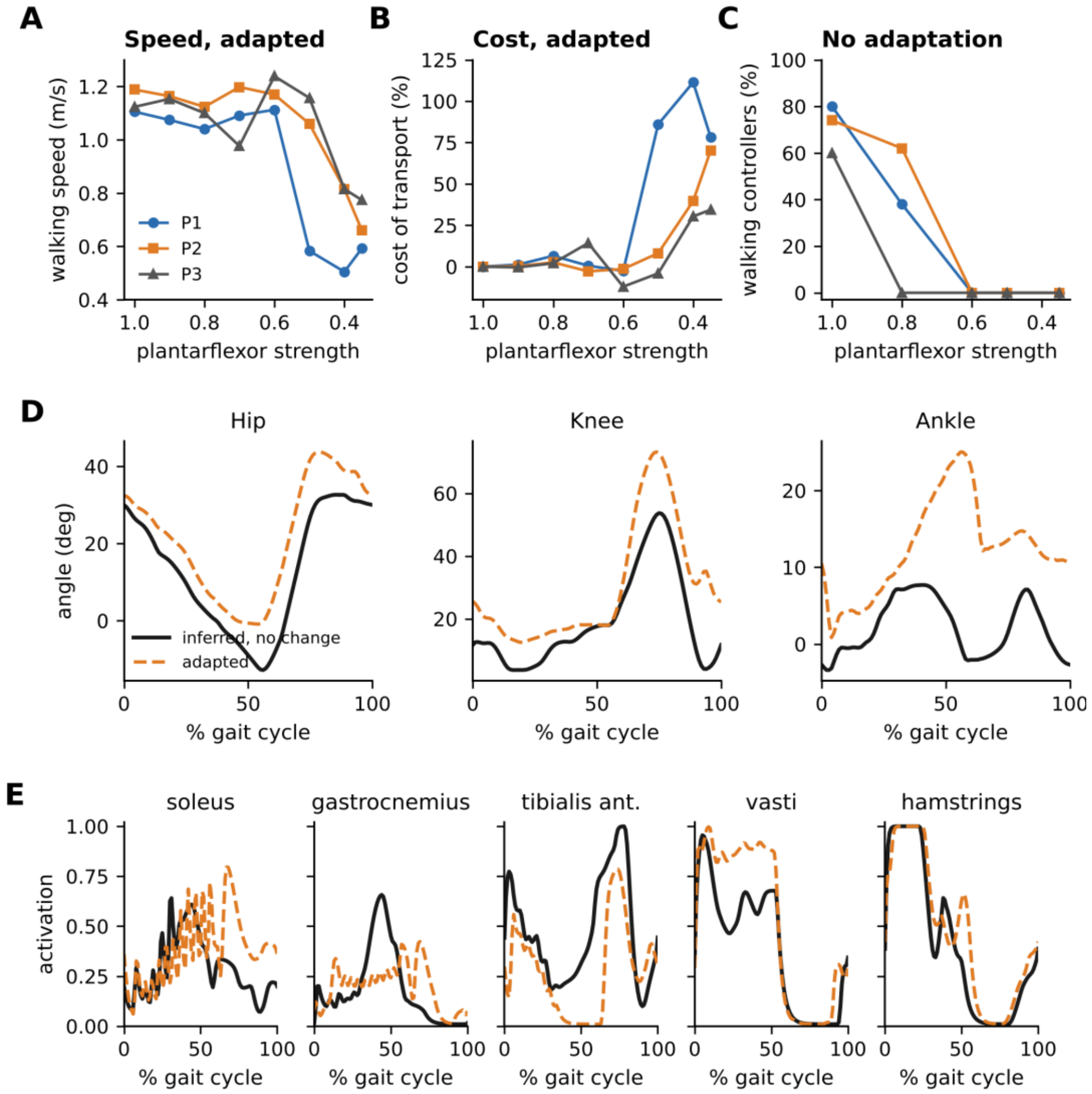

**Fig. 7.** Plantarflexor weakness. (A–B) Walking speed and cost of transport of the adapted controllers at each level of strength (40 s simulations); cost is relative to the best inferred controller with no change. (C) Share of 50 draws around the best inferred controller that walk at each level without adaptation. (D–E) P1, left leg: joint angles and muscle activations of the best inferred controller with no change (black) and of the controller adapted to a strength of 0.35 (orange, dashed).

**Table 2.** Predicted changes in the three participants (P1 / P2 / P3), at the furthest level at which the adapted controller walked for 40 s. Draws walking without adaptation: of 50 draws around the best inferred controller, at that level unless stated. Speed and cost of transport: adapted controller, 40 s simulations; cost relative to the best inferred controller with no change (for the cheaper gaits, corrected for speed). Latent distance: distance of the adapted controller from the best inferred controller; 99% of the controllers drawn for a person lie within 7.31.

| | Draws walking without adaptation (of 50) | Best inferred controller, no adaptation | Speed, adapted (m/s) | Cost of transport, adapted (%) | Latent distance |
| --- | --- | --- | --- | --- | --- |
| Plantarflexor strength 0.35 | 0 / 0 / 0 | falls / falls / falls | 0.59 / 0.66 / 0.77 | +78 / +70 / +34 | 5.2 / 7.3 / 5.9 |
| Reflex gains ×8 | 49 / 45 / 12 (at ×3) | walks / walks / falls | 0.99 / 1.05 / 0.94 | +20 / +19 / +26 | 3.3 / 3.7 / 2.6 |
| Swing gains equal to stance gains | 22 / 5 / 0 | falls / falls / falls | 1.08 / 1.14 / 1.08 | +3 / +3 / +5 | 3.6 / 4.9 / 4.4 |
| Knee-extension and plantarflexion bursts merged | 7 / 1 / 0 | falls / falls / falls | 0.95 / 1.05 / 0.91 | +20 / +14 / +23 | 4.5 / 7.8 / 6.0 |
| Six bursts merged into two (P3: merged 50%) | 0 / 0 / 0 | falls / falls / falls | 1.01 / 1.10 / 0.98 | +16 / +16 / +16 | 16.7 / 11.9 / 4.9 |
| Cheaper gait, within the 99% radius | – | – | 1.15 / 1.15 / 1.18 | −7 / −8 / −6 | 7.3 / 7.3 / 7.3 |
| Cheaper gait, no boundary | – | – | 1.08 / 1.13 / 1.12 | −20 / −23 / −22 | 19.0 / 17.4 / 19.0 |
| No change (best inferred controller) | – | walks / walks / walks | 1.11 / 1.19 / 1.12 | 0 | 0 |

(ii) Increased stretch reflexes. All three participants could walk with gains up to 8 times the inferred ones (Fig. 8A). P1 and P2 walked with increased reflexes even without adaptation. The gait patterns changed, however. At 8 times the gain, the ankle was less dorsiflexed in stance (peak 1–4° against 8–10°), soleus and tibialis anterior were more co-active, speed was 11 to 16% lower and the cost of transport 19 to 26% higher. Removing the modulation had the opposite effect (Fig. 8B). With the swing gains equal to the stance gains, the best inferred controllers fell in all three participants and only 22, 5 and 0 of 50 draws walked, but once adapted the gait was close to normal (cost of transport 3 to 5% higher).

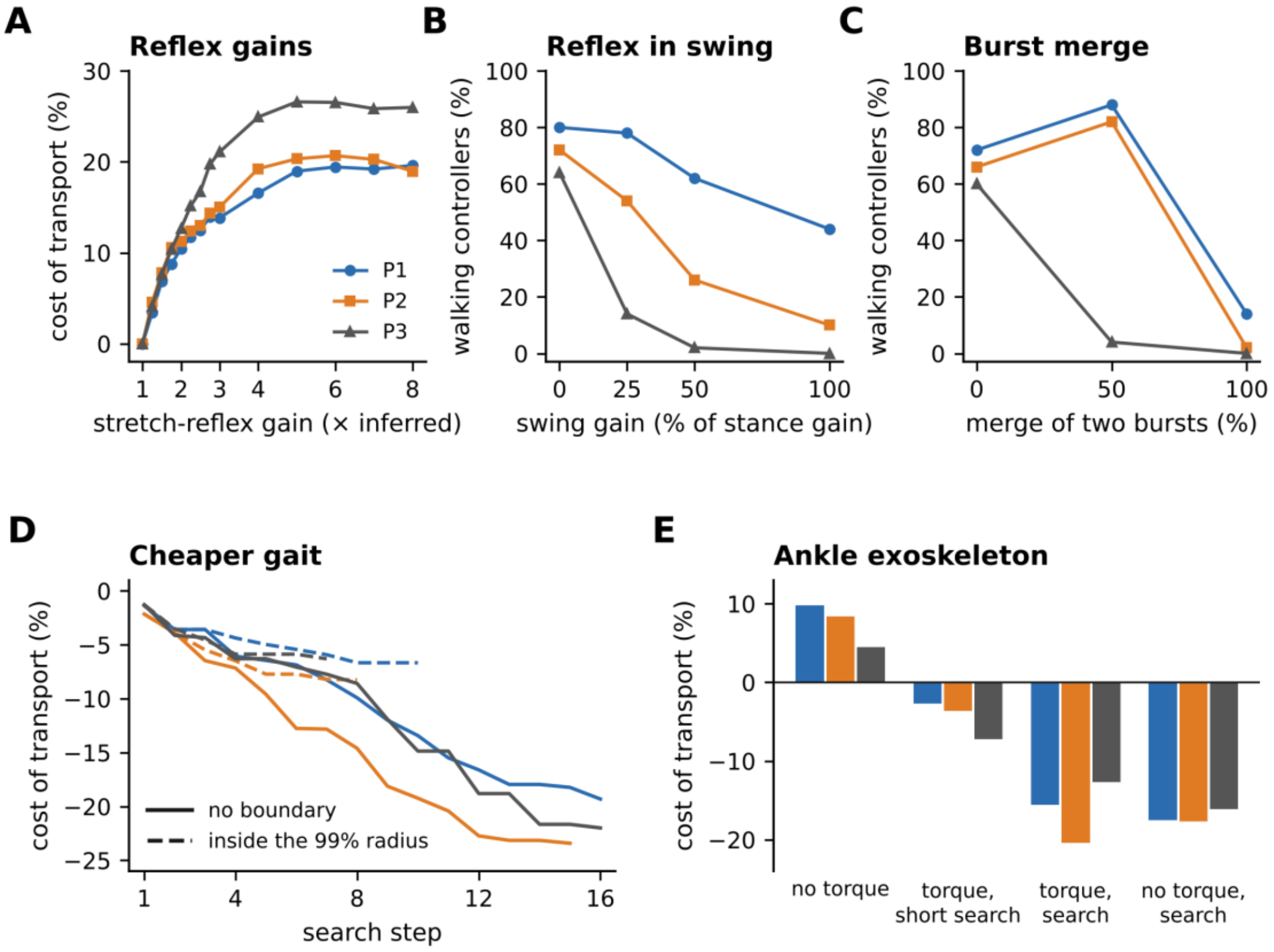

**Fig. 8.** Changes in reflexes, CPG, energy cost and device. (A) Stretch-reflex gains of the plantarflexors multiplied by 1 to 8: cost of transport of the adapted controllers. (B) Swing gains raised towards the stance gains and (C) knee-extension and plantarflexion bursts merged: share of 50 draws around the best inferred controller that walk without adaptation. (D) Cost search: lowest speed-corrected cost of transport found up to each step, without boundary (solid) and within the 99% radius (dashed). (E) Ankle exoskeleton: speed-corrected cost of transport with the device worn without torque, with torque after the short search, with torque after the six-step search, and after the same search without torque. Cost of transport is relative to the best inferred controller with no change and no device. P1: blue circles; P2: orange squares; P3: grey triangles.

(iii) CPG burst timing. Merging the knee-extension and plantarflexion bursts also required adaptation (Fig. 8C). At half merge most draws still walked in P1 and P2 (44 and 41 of 50, against 2 of 50 in P3), but with the bursts fully merged only 7, 1 and 0 of 50 walked, and the best inferred controllers fell. The search reached the full merge in all three participants. The adapted gaits were 12 to 19% slower and cost 14 to 23% more. The left leg, where the bursts were merged, generated 31%, 32% and 43% of the forward propulsion, against 51%, 59% and 49% with no change, while step length stayed nearly symmetric (difference between the two legs below 5% of their sum). When only one of the two bursts was moved, moving the plantarflexion burst made the unadapted controllers fall in all three participants, while moving the knee-extension burst did so only in P3. The merge of six bursts into two was reached in full by P1 and P2 and up to 50% by P3, with the left leg generating 31%, 30% and 37% of the propulsion. Fig. 9 shows the adapted gaits of P1 for the two merges. In both, gastrocnemius was active from early stance instead of peaking at push-off, tibialis anterior and vasti were more active in stance, the ankle dorsiflexed later and the hip extended less in late stance. With six bursts merged into two, the knee was also more flexed at heel strike and the hip more flexed in swing.

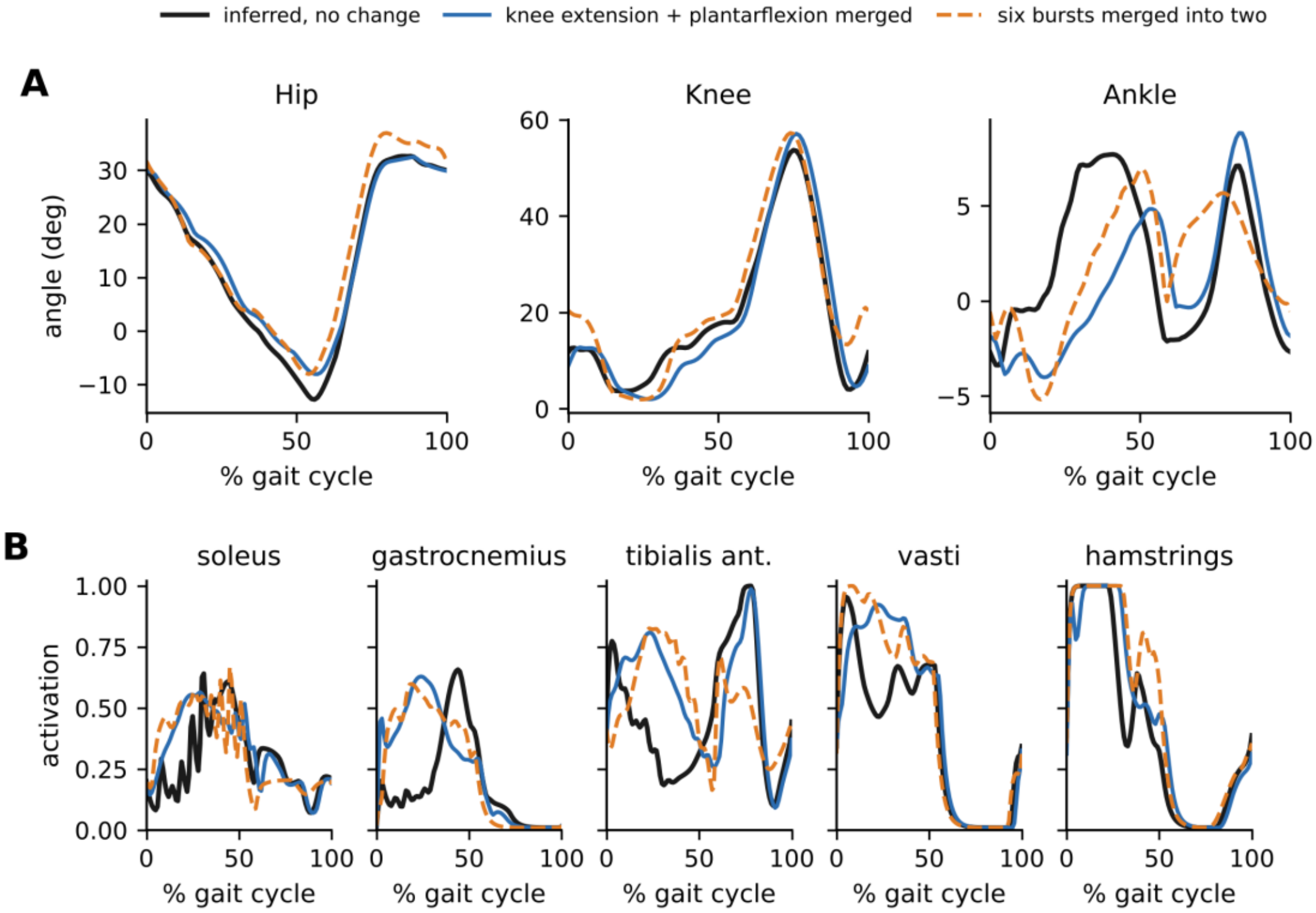

**Fig. 9.** Gaits with merged CPG bursts in P1, left leg. (A) Joint angles and (B) muscle activations of the best inferred controller with no change (black), of the controller adapted to the full merge of the knee-extension and plantarflexion bursts (blue), and of the controller adapted to the merge of six bursts into two (orange, dashed). 40 s simulations.

(iv) Energy cost. Selecting on cost gave cheaper gaits at the same speed (Fig. 8D). Within the 99% radius, the cost of transport was 7.0%, 8.2% and 6.3% lower than that of the best inferred controller, and the selected controllers lay on the boundary. Without the boundary the search kept finding cheaper gaits, down to 19.6%, 23.4% and 22.0% lower, at latent distances of 17 to 19.

(v) Ankle exoskeleton. Wearing the exoskeleton without torque increased the cost of transport by 9.8%, 8.4% and 4.5% (Fig. 8E). With the torque on and after the short search, the cost was 10.8%, 10.8% and 9.7% lower than with the device worn without torque, close to the 10% measured in untrained users [43]. The best inferred controller of P3 fell with the torque on before adaptation. The six-step search with the torque on found gaits 15.6%, 20.4% and 12.7% cheaper than walking with no device. The same search with the device worn without torque found gaits 17.5%, 17.7% and 16.1% cheaper.

The adapted controllers stayed close, in the latent space, to the original inferred set for the weakness and for the reflex changes (Fig. 10A–B). For the weakness, where the 99% boundary was imposed, the adapted controllers at 0.35 lay at latent distances of 5.2, 7.3 and 5.9, and the requested gait had moved by about 2 SD across participants. Their free parameters had moved by 2.0 to 3.0 SD of the inferred set, against 0.5 to 0.9 in the control chains. For the reflex changes and the merge of two bursts, where no boundary was imposed, the distances were 2.6 to 7.8, against 1.3 to 4.0 for their control chains. The merge of six bursts into two took P1 and P2 well outside the 99% radius (16.7 and 11.9). In the cost search without boundary, the cheaper draws lay progressively further from the best inferred controller (Fig. 10C).

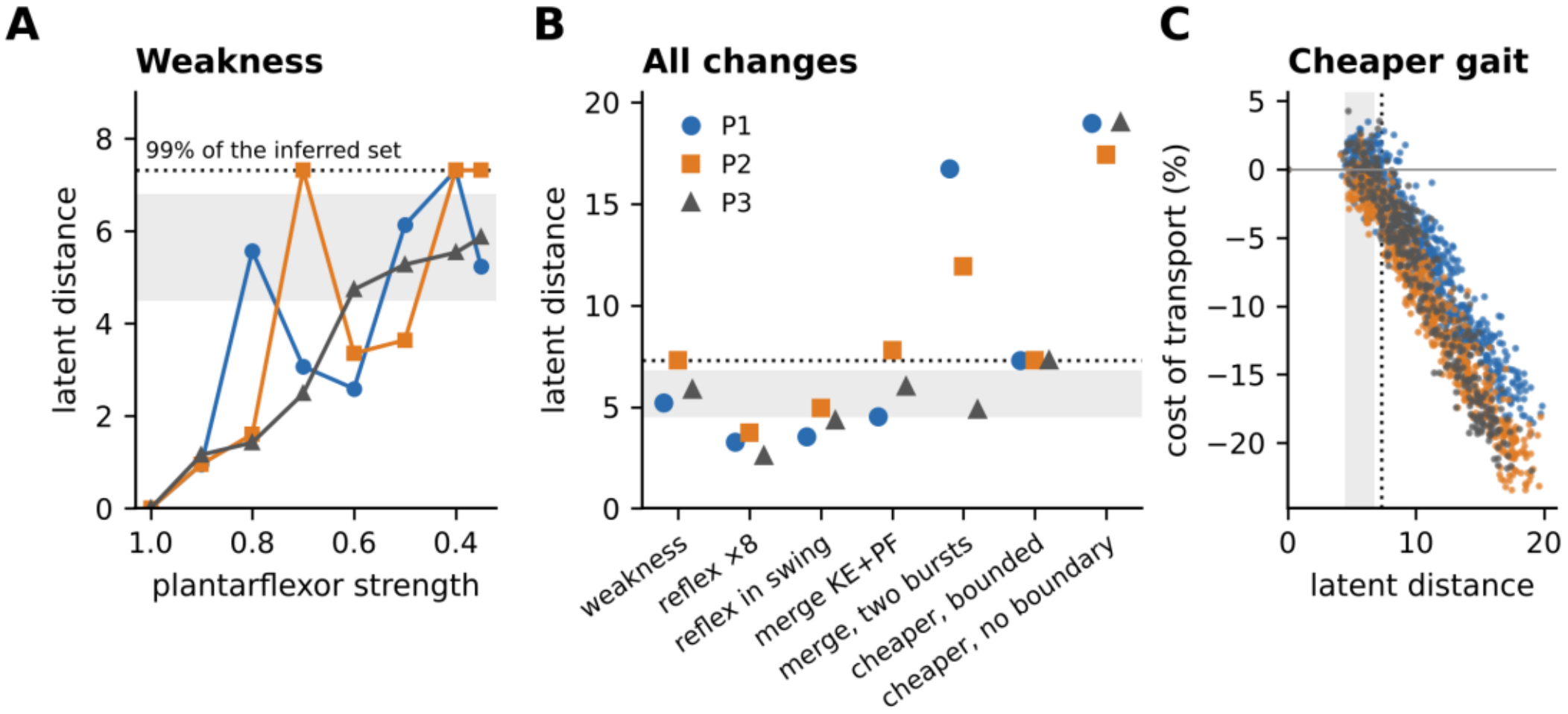

**Fig. 10.** Adaptation in the latent space. (A) Latent distance of the accepted centre from the best inferred controller at each level of weakness. (B) Latent distance of the furthest adapted controller for each change (KE: knee extension; PF: plantarflexion). (C) Cost search without boundary: cost of transport, corrected for speed and relative to the best inferred controller, against the latent distance of each draw that walked within 8% of the starting speed. Dotted line: radius containing 99% of the controllers drawn for a person. Grey band: 5th to 95th percentile of their latent distance. P1: blue circles; P2: orange squares; P3: grey triangles.

## Discussion

We trained a conditional variational autoencoder to infer the parameters of a physiologically constrained CPG/reflex controller from a person's gait and body. We did this both using kinematics only and with kinematics and EMG. For almost every participant not used in training, at least one of the inferred controllers walked on the participant's own model. In both implementations, the best inferred controller was almost as accurate as tracking the participant directly. Participants who walked alike received similar inferred controllers, which was not true for the tracked controllers. In three participants, we then used the latent space of the network to predict changes. A search in this space, with walking as the only criterion, gave controllers that walked with the plantarflexors at 35% of their strength, with stretch reflexes simulating spasticity and with merged CPG bursts.

Predictive simulations of gait mainly generate movement in two ways: by optimising an assumed cost or by imitating recorded data. In the first, the gait is the solution that minimises a cost, found by direct collocation [7, 8], by tuning a reflex controller [9, 10] or by reinforcement learning against a reward [45]. Inverse optimal control (IOC) identifies the weights of the cost from measured data [46–48], but it still returns a gait that is optimal for some weighting of the chosen terms. In [15] we showed, on the same dataset used here and on two different predictive simulation paradigms, that the optimum of standard costs did not reproduce any individual's gait, even at the best of 35 weightings, and that the tracked gait always cost more than the optimum. Differences between a tuned cost function and tracking were also reported by Nguyen et al. [49] and Veerkamp et al. [50]. Optimisation therefore introduces an error in reproducing a person's data, both because the cost function is assumed and because human movement is “good enough” rather than optimal [13, 14].

Tracking, on the other hand, reproduces the data as closely as the model allows, but it must be repeated for each person. Personalised pipelines first track the patient's baseline gait and only then simulate a treatment [6, 16]. Control is personalised mostly through muscle synergies [51], which provide a snapshot of muscle coordination which includes both descending and feedback-driven responses. Recent methods identify personalised reflex circuits from data, with a separate optimisation for each subject [17].

Imitation provides a second way to reproduce recorded movement. Policies trained by reinforcement learning imitate recorded motion on torque-driven characters [18] and on musculoskeletal models [19, 20, 52]. More recent frameworks train such policies by backpropagation through a differentiable simulator [53] or a learned world model [54], on full-body models with more than 350 muscles. On a physics-based avatar, a policy personalised from a single walking trial reproduced the gait of stroke survivors and predicted their walking on slopes and stairs [21]. Generative models trained on the recorded gait of many people, such as GaitDynamics [55] and GaitEncoder [56], generate changes directly in the kinematics, for example with running speed [55] or after hip arthroplasty [56]. Generative and Bidirectional GaitNet map between gait and anatomy [57, 58], and adversarial motion priors combine recorded motion with a task reward [59]. In all of these approaches, control is either encoded in the weights of a policy or not represented at all, so a change cannot be applied to a specific neural mechanism, such as a reflex gain or the timing of a burst. It is imposed on the body, the task or the gait itself.

Our network solves the same inverse problem, from gait to control, but its output is a set of controller parameters that represent a simplified version of known spinal processes [23]. Each inferred controller can then be analysed and edited to represent specific changes in control. In our study, we used a hybrid CPG/reflex controller with 161 parameters, and tracking took several thousand simulations per person. The network needed 101 simulations and achieved results comparable to tracking, without assuming a cost a priori. The computational cost of our approach is that of building the training databases, as in other simulation-based inference problems [24, 25].

The problem with representations of neural control is that the components of control cannot be measured, but only estimated from experimental results. In models of neural circuits, very similar activity can arise from widely different sets of parameters [60], and multi-parameter biological models leave most of their parameters poorly constrained by data [61]. This was also reflected in our tracked controllers. Even after regularisation toward a reference, similar gaits had unrelated controllers in the kinematics-only analysis ($\rho = 0.07$) and only weakly related controllers in the kinematics+EMG analysis ($\rho = 0.23$). The inferred controllers instead followed gait similarity ($\rho = 0.71$ and $0.78$), possibly due to the data augmentation that derived from the generation of a synthetic training set. Thus our network, when fed a gait, resolves the redundancy among possible controllers in the same way for every person, so controllers become comparable across people.

In our networks, EMG added a constraint that improved the overall tracking. Many combinations of muscle forces produce the same joint motion [62], and in [15] the cost-function optima of both a neural controller and a direct collocation framework had realistic kinematics but EMG that correlated poorly with the measured one. In the kinematics+EMG analysis, gastrocnemius, tibialis anterior and vasti activity matched the measured EMG reasonably well, and the best inferred gaits matched EMG about as well as tracking did. Without EMG, the activations of both the tracked and the best inferred gaits correlated poorly with the measured EMG, although their joint-angle errors were similar (Table 1). Hamstrings and rectus femoris matched poorly, in what is likely a limitation of our proposed neural architecture, as we showed that direct collocation can achieve good tracking of these muscles on a similar biomechanical model [15]. Imitation shows a similar effect. Training walking policies with measured EMG as an added constraint steered the policy output toward EMG-consistent solutions with similar joint kinematics [63].

Because the network returns, for each person, a set of walking controllers with explicit parameters, it offers relatively simple routes to prediction. Here we tested three of them. The body, as in all other frameworks, can be changed, for example by weakening the plantarflexors or adding an orthosis, and the person's controllers simulated again on the new model, as in the predictive simulations of Ong et al. [2] and Waterval et al. [5]. In those studies the controller is optimised again on the changed model. Here it was adapted only within the latent space, with no assumed cost and the search reached 35% of plantarflexor strength in all three participants. The adapted gaits were slower, with more ankle dorsiflexion in stance and a smaller gastrocnemius burst at push-off, in the direction described for plantarflexor weakness [2, 3]. The control itself can be changed directly, for example by raising stretch-reflex gains to represent spasticity or lowering them to represent its treatment. Raising the gains alone was tolerated with little adaptation, while removing the suppression of the reflex in swing made the inferred controllers fall and required the rest of the controller to adapt. This agrees with simulations in which a reduced suppression of spindle feedback in swing contributed largely to the deviations of hemiparetic gait [39]. Merging two CPG bursts, a simple representation of the merged modules observed after stroke [40] and in cerebral palsy [41], was also achieved by a search in latent space. The adapted gaits changed in the direction reported for these populations.

After stroke, a common merge joins the early-stance extensors with the plantarflexors, and fewer modules are associated with slower walking and with more asymmetric propulsion [40]. In simulations of this merge, the plantarflexors are excited from early stance, which increases braking and reduces their propulsion in late stance [64]. In cerebral palsy, gastrocnemius is also more active in early stance [41], and a model controlled with two synergies could not reproduce unimpaired gait and needed almost twice the plantarflexor effort [65]. In our simulations gastrocnemius was also active from early stance, the gait was slower and more costly, and the leg with the merged bursts generated less propulsion. The changes were smaller than in patients, who after stroke walk at about half the speed of healthy adults [40], and step length stayed nearly symmetric. This is expected, because we changed only the timing of the bursts of one leg on a healthy model, with no weakness, spasticity or contracture. Finally, the controller can be selected from the set by a cost instead of a tracking score, so that the predicted gait is biased toward that cost without being forced to its optimum [66]. Within the region that contains 99% of a person's inferred controllers, this gave gaits 6 to 8% cheaper at the same speed. We show that even cheaper gaits existed further away in latent space, but outside the set inferred for the person. In all these three cases the change acts on the person's own controllers, and the adaptation to changes in the body, in the reflexes and in the CPG needed no assumption of cost function optimality.

The simulation of an ankle exoskeleton shows that this approach can be extended to simulating the effect of assistive devices. The inferred controllers walked with the device, although the network was never trained with one. With the torque on, they saved about 10% of the energy against the device worn without torque, similar to what is seen in untrained users [43]. A longer search reduced the cost further, to 13–20% below walking without the device. However, similar reductions were also found with the device worn without torque. These further savings therefore come from cheaper gaits that the model can reach with or without assistance, and not only from a better use of the torque. The larger savings of trained users (31% [43]) were not reproduced, suggesting that in order to replicate such changes, they need to be included in the training set.

These predictions have limitations. They were obtained in three healthy participants and on one planar model, and they were not compared with measured data of people with the same changes. Their aim was just to provide examples of changes that could be simulated within this framework. The only selection criterion used during the search in latent space was finding gaits that did not fall, so more comprehensive criteria may improve the search. Finally, the reflex gains are shared by the two legs, so reflex changes were bilateral.

In conclusion, we show that a network trained on simulated walking can infer, from a person's gait and body, the parameters of a physiologically constrained controller that walks on that person's model, as accurately as tracking and at a fraction of the cost. We also show that the space of controllers inferred for a person can be searched to predict how that person would walk after a change in the body, in the reflexes, in the CPG or in the task. This work represents a step toward an alternative to optimisation for generating predictions using explicit neural representations of gait control, in which the gait of a specific person can be reproduced, with limited simulations, directly from their own data and mapped into a modifiable representation.

## Use of generative AI tools

Generative AI tools (Claude, Anthropic) were used to assist in writing the analysis code and editing the text. The author conceived and directed the study, revised the text and takes full responsibility for the content of this paper.